\documentclass[letterpaper]{article} 
\usepackage[preprint]{aaai2027}  
\usepackage[hyphens]{url}  
\usepackage{graphicx} 
\usepackage{natbib}  
\usepackage{caption} 
\usepackage{amsmath}
\usepackage{amsfonts}
\usepackage{booktabs}

\title{SemChartGS: Semantic Chart-Conditioned Reconstruction of Textured Mesh Assets from Gaussian Splatting}
\author{
    Junyi Zhang\textsuperscript{\rm 1},
    Yuanchuan Wang\textsuperscript{\rm 1},
    Qichao Wang\textsuperscript{\rm 1},
    Min Zhang\textsuperscript{\rm 1,\rm 2,\rm 3}\corresponding
}
\affiliations{
    \textsuperscript{\rm 1}Zhejiang University\\
    \textsuperscript{\rm 2}Shanghai Institute for Advanced Study-Zhejiang University\\
    \textsuperscript{\rm 3}Shanghai Institute for Mathematics and Interdisciplinary Sciences\\
    \{gavin.jy, min\_zhang\}@zju.edu.cn
}

\begin{document}

\maketitle

\begin{abstract}
Gaussian Splatting enables high-quality novel-view synthesis, but its unconnected primitives lack the face connectivity, UV coordinates, and texture maps required by standard mesh assets.
Existing Gaussian-to-mesh methods recover increasingly accurate surfaces but do not jointly address compact, regular tessellation, UV parameterization, and explicit textures.
This limitation stems from handling geometry, topology, UVs, and appearance separately, without a shared structure linking Gaussian evidence to mesh faces and texture domains.
We therefore present SemChartGS, which reconstructs UV-textured mesh assets from calibrated multi-view images using a trained Gaussian Splatting representation.
Our key insight is to organize Gaussian geometry and semantic features into \emph{semantically guided surface charts} shared by mesh refinement and UV parameterization.
Building on this shared representation, our \emph{chart-conditioned mesh refinement} jointly optimizes geometry and topology under multi-view and chart-local supervision, while the final same-chart regions define coherent UV domains for Gaussian color transfer and texture refinement.
Experiments across multiple datasets show that SemChartGS achieves competitive surface accuracy while using the fewest vertices and attaining the lowest mean triangle aspect ratio.
It also produces $64\times$ fewer UV islands than the next-best baseline.
The exported assets enable effective texture editing and robust surface simulation.
\end{abstract}

\section{Introduction}
\label{sec:introduction}

Gaussian Splatting enables efficient, high-quality novel-view synthesis~\cite{kerbl3Dgaussians,huang20242d}, but its unconnected primitives lack the explicit face connectivity, UV coordinates, and texture maps required by conventional graphics pipelines. Starting from calibrated multi-view images, our goal is to construct a standard UV-textured mesh asset through a trained 2D Gaussian Splatting (2DGS) representation. Such an asset must preserve surface fidelity while providing compact and regular tessellation, reliable topology, and editable appearance for content editing, graphics rendering, and surface simulation.

\begin{figure}[!t]
  \centering
  \includegraphics[width=\columnwidth]{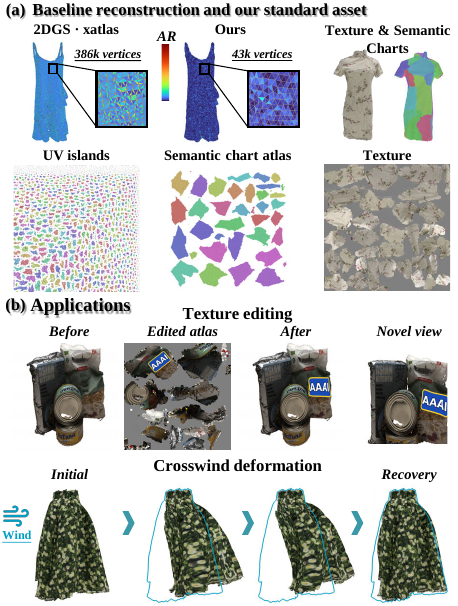}
\caption{SemChartGS outputs and applications.
(a) Asset comparison between a 2DGS mesh parameterized with xatlas and our UV-textured mesh asset, including vertex count, triangle aspect-ratio (AR) maps, UV atlases, texture, and semantic chart visualization. Insets magnify local wireframes for comparing tessellation regularity.
(b) Texture editing and crosswind surface simulation using the exported asset.}
  \label{fig:teaser}
\end{figure}

Existing splatting-based surface reconstruction methods have developed along three main lines.
Depth-fusion approaches render geometric observations and fuse them into meshes, with 2DGS and PGSR using planar Gaussians and RaDe-GS retaining volumetric 3D Gaussians~\cite{huang20242d,chen2024pgsr,zhang2024rade}.
Field-based methods instead define continuous surfaces through the density level set of SuGaR, the opacity field of GOF, or the unsigned distance field of GaussianUDF before mesh extraction~\cite{guedon2024sugar,yu2024gaussian,li2025gaussianudf}.
More recent methods bring the mesh into optimization, with MILo repeatedly reconstructing it during training and MeshSplatting directly optimizing triangle primitives before forming an opaque connected mesh~\cite{guavsdon2025milo,held2025meshsplatting}.
This progression moves from post-hoc extraction toward mesh-aware optimization, but the main objective remains surface geometry.
Compact and regular tessellation, coherent UV domains, and explicit textures are still not jointly addressed as a unified asset objective, while retained appearance is typically tied to vertices or method-specific primitives.

\textbf{The fundamental difficulty is not a particular mesh extractor, but the structural mismatch between Gaussian representation and textured mesh assets.} Gaussians are unconnected, overlapping, and translucent, with view-dependent appearance. A textured mesh instead requires explicit face connectivity, parameterizable local domains, and stable texel colors. Conversion must therefore coordinate surface recovery, topology refinement, UV parameterization, and appearance aggregation. Treating these stages independently can break correspondence among Gaussians and final mesh assets, resulting in semantically inconsistent correspondences, unsupported faces, and fragmented UV islands. A shared local representation is needed across geometry, topology, UV parameterization, and appearance conversion.

\textbf{Our key insight is to organize Gaussian geometry and semantic features into \emph{semantically guided surface charts} that provide shared local domains for mesh refinement and UV parameterization}.
Based on this insight, we propose SemChartGS, whose \emph{Gaussian VSA} constructs the charts and transfers their labels and local Gaussian support to a mesh carrier.
Its \emph{chart-conditioned mesh refinement} uses these local domains to jointly optimize geometry and topology with multi-view geometric evidence, silhouettes, and chart-local Gaussian support.
The final same-chart regions define the UV domains, and Gaussian appearance is transferred to an explicit texture refined under multi-view supervision.
As illustrated in Figure~\ref{fig:teaser}, the resulting assets combine compact, regular meshes with coherent UV islands and support texture editing and surface simulation.

Experiments across multiple datasets demonstrate that our method maintains competitive surface accuracy while using the fewest vertices and attaining a mean triangle aspect ratio as low as 1.25, resulting in compact and regular tessellation.
Textured-asset evaluations further show that it produces $64\times$ fewer UV islands than the next-best baseline and achieves the highest PSNR and SSIM.
Downstream evaluations further show effective texture editing and the best results in both crosswind and drop simulations.

Our contributions are summarized as follows.
\begin{itemize}
    \item We introduce \emph{semantically guided surface charts} that organize 2D Gaussian geometry and semantic features into local domains shared by Gaussian correspondence, mesh refinement, and final UV parameterization.
    \item We develop \emph{chart-conditioned mesh refinement} that jointly refines mesh geometry and topology by combining multi-view geometric evidence with silhouette and chart-local Gaussian supervision.
    \item Extensive experiments show that our method achieves competitive surface accuracy while producing compact, regular meshes with much lower UV fragmentation, high-quality rendering, and robust simulation.
\end{itemize}

\section{Related Work}
\label{sec:related_work}

\subsection{Gaussian Splatting}

3D Gaussian Splatting (3DGS)~\cite{kerbl3Dgaussians} uses anisotropic Gaussians for real-time, high-quality novel-view synthesis.
2DGS~\cite{huang20242d} replaces volumetric Gaussians with oriented planar disks and surface regularization for geometric reconstruction.
Neither representation directly provides the face connectivity, UV coordinates, or texture atlas of a standard mesh asset.

Feature 3DGS~\cite{zhou2023feature3dgs}, LangSplat~\cite{qin2023langsplat}, Gaussian Grouping~\cite{ye2023gaussiangrouping}, and PartField~\cite{liu2025partfield} enrich 3D representations with semantic, language, instance, or part-aware features.
While these features mainly support querying, segmentation, or editing, SemChartGS combines them with Gaussian geometry to construct \emph{semantically guided surface charts} shared by topology refinement and UV parameterization.

\subsection{Gaussian Surface Reconstruction}

Gaussian surface reconstruction has evolved from post-hoc surface extraction toward mesh-aware optimization.
Early depth-fusion methods render surface observations from planar or volumetric Gaussians and fuse them into meshes~\cite{huang20242d,chen2024pgsr,zhang2024rade}.
Field-based methods instead extract isosurfaces from Gaussian-derived density, opacity, or unsigned distance fields~\cite{guedon2024sugar,yu2024gaussian,li2025gaussianudf}.
Recent mesh-aware or mesh-native methods further introduce explicit meshes or triangles into optimization~\cite{guavsdon2025milo,cao2025omega,held2025meshsplatting}.
This progression substantially improves geometry and mesh-based rendering, but does not jointly optimize compact regular tessellation, coherent UV domains, and editable textures as a unified asset objective.

Texture-GS~\cite{xu2024texturegs} disentangles appearance from Gaussian attributes through a learned UV mapping and a 2D texture, but retains unconnected Gaussian geometry without mesh faces or a mesh UV atlas.
Classical VSA partitioning with LSCM/ABF++~\cite{cohen2004variational,levy2002least,sheffer2005abf} and part-based unwrapping such as PartUV~\cite{wang2025partuv} organize and flatten a fixed mesh, but do not use Gaussian semantics and local surface evidence to jointly constrain topology and parameter domains.
In contrast, SemChartGS shares \emph{semantically guided surface charts} across Gaussian evidence, face topology, and UV domains.

\begin{figure*}[t]
  \centering
  \includegraphics[width=\textwidth]{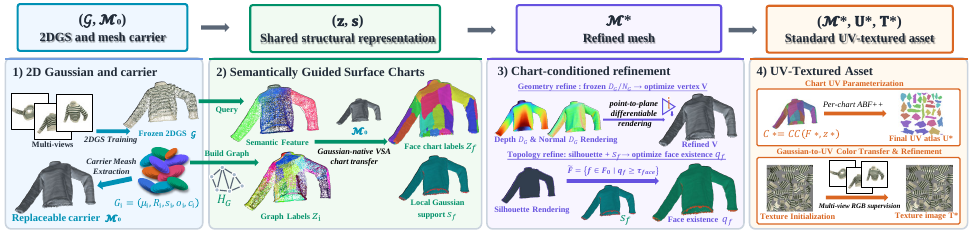}
  \caption{
  Overview of SemChartGS.
  (1) A trained 2DGS provides surface-aligned evidence, while replaceable surface extraction and remeshing produce a regular carrier.
  (2) Gaussian VSA organizes Gaussian geometry and queried semantic features into surface charts, transferring face labels and local support to the carrier.
  (3) Chart-conditioned differentiable rendering refines vertex positions and candidate-face existence before topology materialization.
  (4) The final charts define UV domains, after which Gaussian color transfer and multi-view supervision initialize and refine the texture.}
  \label{fig:pipeline}
\end{figure*}

\section{Method}
\label{sec:method}

Figure~\ref{fig:pipeline} illustrates the overall framework of SemChartGS.
Starting from calibrated multi-view images, we train a standard 2DGS~\cite{huang20242d} representation $\mathcal G$ and obtain a carrier mesh $\mathcal M_0$ through replaceable surface extraction and global isotropic remeshing.
SemChartGS organizes 2D Gaussian geometry and semantic features into \emph{semantically guided surface charts}, transferring face-chart labels $\mathbf z$ and local Gaussian support $\mathbf s$ to the carrier.
Chart-conditioned mesh refinement then produces $\mathcal M^\star$, followed by final-topology UV coordinates $\mathbf U^\star$ and a texture $\mathbf T^\star$ initialized from Gaussian appearance and refined under multi-view supervision.
The pipeline is summarized as
\[
(\mathcal G,\mathcal M_0)
\rightarrow(\mathbf z,\mathbf s)
\rightarrow\mathcal M^\star
\rightarrow(\mathcal M^\star,\mathbf U^\star,\mathbf T^\star).
\]

\subsection{Preliminaries}
\label{sec:preliminaries}

\paragraph{2D Gaussian Splatting.}
We follow 2DGS~\cite{huang20242d} and fit the calibrated multi-view images with $N$ oriented planar Gaussians, $\mathcal{G}=\{g_i\}_{i=1}^{N}$, as surface-aligned geometric evidence.
Each Gaussian $g_i=(\boldsymbol{\mu}_i,\mathbf{R}_i,\mathbf{s}_i,o_i,\mathbf{c}_i)$ has center $\boldsymbol{\mu}_i\in\mathbb{R}^{3}$, rotation $\mathbf{R}_i\in\mathbb{R}^{3\times3}$, in-plane scale $\mathbf{s}_i\in\mathbb{R}^{2}$, opacity $o_i\in\mathbb{R}$, and appearance parameters $\mathbf{c}_i$, with the last column of $\mathbf{R}_i$ defining the normal $\mathbf{n}_i\in\mathbb{R}^{3}$.
For pixel $\mathbf{p}$ in view $v$, front-to-back compositing of the depth-sorted Gaussians gives
\begin{equation}
\mathbf{C}_G^v(\mathbf{p})=\sum_i \mathbf{c}_i^v o_iG_i^v(\mathbf{p})\prod_{j<i}\left(1-o_jG_j^v(\mathbf{p})\right),
\label{eq:2dgs_rendering}
\end{equation}
where $G_i^v(\mathbf{p})$ denotes the response of the $i$-th projected Gaussian at this pixel, and $\mathbf{c}_i^v$ is its view-dependent color.
The renderer also outputs accumulated opacity $A_G^v$, median surface depth $D_G^v$, and a Gaussian-normal map $N_G^v$.
Frozen depth and normals supervise geometry refinement, while opacity identifies valid regions.
We obtain a coarse surface through Poisson reconstruction~\cite{kazhdan2006poisson} or TSDF fusion~\cite{curless1996volumetric}, then isotropically remesh it~\cite{botsch2004remeshing} into the initial carrier $\mathcal{M}_0=(\mathbf V_0,F_0)$ of vertices and candidate faces.

\subsection{Semantically Guided Surface Charts}
\label{sec:chart_representation}

Carrier connectivity does not associate Gaussians and faces with local surface domains, while mesh-only charts discard Gaussian geometry and part semantics, weakening local refinement and fragmenting UV islands.
We therefore construct \emph{semantically guided surface charts} and transfer them to the carrier as connected domains shared across correspondence, refinement, and UV mapping.

\paragraph{Gaussian VSA.}
Inspired by Variational Shape Approximation~\cite{cohen2004variational}, Gaussian VSA adapts alternating region assignment and proxy refitting to unconnected 2D Gaussians.
A scale-aware surface graph provides local adjacency, while frozen PartField features~\cite{liu2025partfield} augment geometric proxies to separate nearby regions with different part semantics. Feed-forward PartField queries 3D Gaussian centers directly without costly per-scene lifting (e.g., $>10$h in Feature 3DGS~\cite{zhou2023feature3dgs}) or RGB dependence.

Specifically, we query PartField at each retained Gaussian center to obtain a semantic feature $\mathbf f_i$ and construct a sparse surface graph $\mathcal H_G=(\mathcal G,\mathcal E_G)$ connecting spatial neighbors with compatible tangent planes and normals.
Given $K$ charts, each chart $k$ is represented by a proxy $\mathcal P_k=(\bar{\boldsymbol{\mu}}_k,\bar{\mathbf n}_k,\rho_k,\bar{\mathbf f}_k)$ containing its center, mean normal, spatial normalization scale, and mean semantic feature. The assignment cost of Gaussian $i$ to chart $k$ is
\begin{equation}
C_{ik}
=\lambda_p d^{\mathrm{plane}}_{ik}
+\lambda_n d^{\mathrm{normal}}_{ik}
+\lambda_s d^{\mathrm{sem}}_{ik}
+\lambda_b C_{\mathrm{bal}}(i,k),
\label{eq:chart_assignment}
\end{equation}
where the four terms measure normalized point-to-plane distance, normal discrepancy, semantic-feature distance, and chart-size balance, respectively, and the corresponding $\lambda$ coefficients weight these costs. Alternating graph-constrained assignment along $\mathcal E_G$ with proxy refitting yields a chart label $z_i\in\{1,\ldots,K\}$ for every Gaussian.

\paragraph{Chart Transfer and Support.}
We transfer Gaussian labels to carrier faces by opacity- and geometry-weighted voting, then enforce face connectivity and merge small regions to obtain coherent labels $z_f$.
For each vertex $v$, we retain only Gaussians in its same-chart neighborhood $\mathcal N_z(v)$.
Each retained Gaussian $i$ receives a correspondence weight $w_{vi}$ based on opacity, normal agreement, and robust spatial and point-to-plane compatibility.
These weights are aggregated into vertex confidence $c_v$, and the confidences of the three vertices are averaged to obtain its Gaussian support $s_f$,
\begin{equation}
c_v=1-\exp\!\left(-\sum_{i\in\mathcal N_z(v)}w_{vi}\right),
\qquad
s_f=\frac{1}{3}\sum_{v\in f}c_v.
\label{eq:face_gaussian_support}
\end{equation}
Here, $c_v,s_f\in[0,1]$ denote vertex correspondence confidence and same-chart face support, providing local matches for refinement and connected domains for the UV atlas.

\subsection{Chart-Conditioned Mesh Refinement}
\label{sec:geometry_topology}

Moving carrier vertices cannot remove spurious faces without same-chart Gaussian support, while global correspondences may mix nearby parts or opposite sides of a thin surface.
We therefore use the charts to restrict local correspondences and jointly optimize continuous vertex positions and candidate-face existence under a shared representation.

\paragraph{Geometry and Face Existence.}
We first obtain a surface-aligned, topology-safe initialization $\mathbf V_p$ by weighted point-to-plane projection onto same-chart Gaussians, stabilized by within-chart smoothing and seam-aware displacement attenuation.
We then jointly optimize continuous vertex positions $\mathbf V$ and a soft existence probability $q_f=\sigma(a_f/\tau)$ for every candidate face $f\in F_0$, where $a_f$ is a trainable face logit, $\tau$ is a temperature, and $\sigma$ is the sigmoid function.
The probability $q_f$ gates rendered color and opacity, while the candidate face remains fixed during optimization.
The refinement objective groups three complementary constraints: silhouette alignment, geometric alignment to the frozen 2DGS, and chart-conditioned face existence,
\begin{equation}
\mathcal L_{\mathrm{ref}}
=\lambda_{\mathrm{sil}}\mathcal L_{\mathrm{sil}}
+\lambda_{\mathrm{geo}}\mathcal L_{\mathrm{geo}}
+\lambda_{\mathrm{face}}\mathcal L_{\mathrm{face}}.
\label{eq:refinement_objective}
\end{equation}
The three $\lambda$ coefficients weight these objectives.
The silhouette term aligns boundaries and holes, the geometry term updates vertices from frozen 2DGS depth and normals, and the face-existence term aligns face probabilities with the chart-local support in Eq.~\eqref{eq:face_gaussian_support},
\begin{equation}
\mathcal L_{\mathrm{sup}}
=\frac{1}{|F_0|}\sum_{f\in F_0}(q_f-s_f)^2.
\label{eq:face_support_loss}
\end{equation}
A high-support keep term, same-chart total variation, and binarization stabilize $q_f$, while chart-balanced multi-view residuals prevent large charts from dominating.
Frozen depth and normals update only vertices, whereas silhouettes and chart-local support supervise face probabilities.

\paragraph{Topology Materialization.}
After optimization, we threshold the soft face probabilities to form a candidate set,
\begin{equation}
\widetilde F=\{f\in F_0\mid q_f\geq\tau_{\mathrm{face}}\}.
\label{eq:topology_materialization}
\end{equation}
Using materialization threshold $\tau_{\mathrm{face}}$, we cap probability-based removal, discard degenerate faces and isolated face-adjacency fragments, and compact unused vertices, yielding $\mathcal M^\star=(\mathbf V^\star,F^\star)$ and chart labels $\mathbf z^\star$.
This removes carrier faces that lack same-chart Gaussian support or conflict with multi-view silhouettes rather than merely displacing them.

\subsection{UV-Textured Asset}
\label{sec:asset_realization}

To convert the refined mesh into a standard textured asset, we recompute UV coordinates over materialized chart domains, transfer Gaussian colors to the atlas, and refine the explicit texture under multi-view supervision.

\paragraph{Chart UV Parameterization.}
Because materialization changes the face set, we use connected components of equally labeled final faces, $\mathcal C^\star=\operatorname{CC}(F^\star,\mathbf z^\star)$, as parameterization domains, unwrap each with ABF++~\cite{sheffer2005abf}, and pack them into an atlas,
\begin{equation}
\mathbf U^\star
=\operatorname{Pack}\!\left(
\{\operatorname{Param}(C)\mid C\in\mathcal C^\star\}
\right)
\in\mathbb R^{|F^\star|\times3\times2}.
\label{eq:final_uv}
\end{equation}
The charts determine which faces share a parameterization domain, whereas a standard parameterization solver only unwraps each prescribed domain.

\paragraph{Texture Initialization and Refinement.}
To initialize the texture, we project filtered Gaussian centers onto the final mesh, obtain atlas coordinates $\mathbf u_i$ via barycentric weights $\mathbf b_i$ on the closest face $\hat f_i$, and aggregate colors into $\mathbf T_0$,
\begin{equation}
\mathbf u_i=\sum_{m=1}^{3}b_{im}\mathbf U^\star_{\hat f_i,m},
\qquad
\mathbf T_0(\mathbf u)
=\frac{\sum_{i\in\mathcal I}\omega_i(\mathbf u)\mathbf c_i^{\mathrm{DC}}}
{\sum_{i\in\mathcal I}\omega_i(\mathbf u)+\epsilon}.
\label{eq:gaussian_uv_initialization}
\end{equation}
Here, $\mathcal I$ contains Gaussians retained by opacity and surface-distance filtering, $\omega_i$ is a scale-adaptive UV weight, $\mathbf c_i^{\mathrm{DC}}$ is view-independent color, and $\epsilon$ ensures numerical stability.
With geometry, topology, and UVs fixed, we optimize
\begin{equation}
\begin{aligned}
\mathbf T^\star
&=\arg\min_{\mathbf T}
\sum_{v\in\mathcal V_{\mathrm{train}}}\mathcal L_{\mathrm{tex}}^v,\\
\mathcal L_{\mathrm{tex}}^v
&=(1-\lambda_{\mathrm{DSSIM}})\mathcal L_{1,w}^v
+\lambda_{\mathrm{DSSIM}}\mathcal L_{\mathrm{DSSIM}}^v.
\end{aligned}
\label{eq:texture_refinement}
\end{equation}
where $\mathcal V_{\mathrm{train}}$ is the set of training views, $\mathcal L_{\mathrm{DSSIM}}^v=1-\operatorname{SSIM}^v$~\cite{wang2004image}, and $\lambda_{\mathrm{DSSIM}}$ controls the DSSIM fraction of the appearance objective.
The weighted $\ell_1$ term uses the foreground mask and detached mesh opacity.
The final output is the standard mesh asset $\mathcal A^\star=(\mathcal M^\star,\mathbf U^\star,\mathbf T^\star)$, ready for use in conventional graphics pipelines.

\section{Experiments}
\label{sec:experiments}

\subsection{Experimental Setup}
\label{sec:experimental_setup}

\paragraph{Datasets and Protocols.}
We evaluate SemChartGS on the standard subsets of DeepFashion3D (DF3D)~\cite{zhu2020deep} and DTU~\cite{jensen2014large}. DF3D contains 12 garments, each with 72 calibrated $1024\times1024$ images and a ground-truth point cloud. DTU contains 15 closed-object scenes with 49 or 64 calibrated $1600\times1200$ images and official reference scans. We use Poisson reconstruction~\cite{kazhdan2006poisson} for the open, thin DF3D surfaces and foreground-masked bounded TSDF fusion~\cite{curless1996volumetric} for DTU. Each choice is fixed across its dataset.

\begin{figure*}[t]
  \centering
  \includegraphics[width=0.86\textwidth]{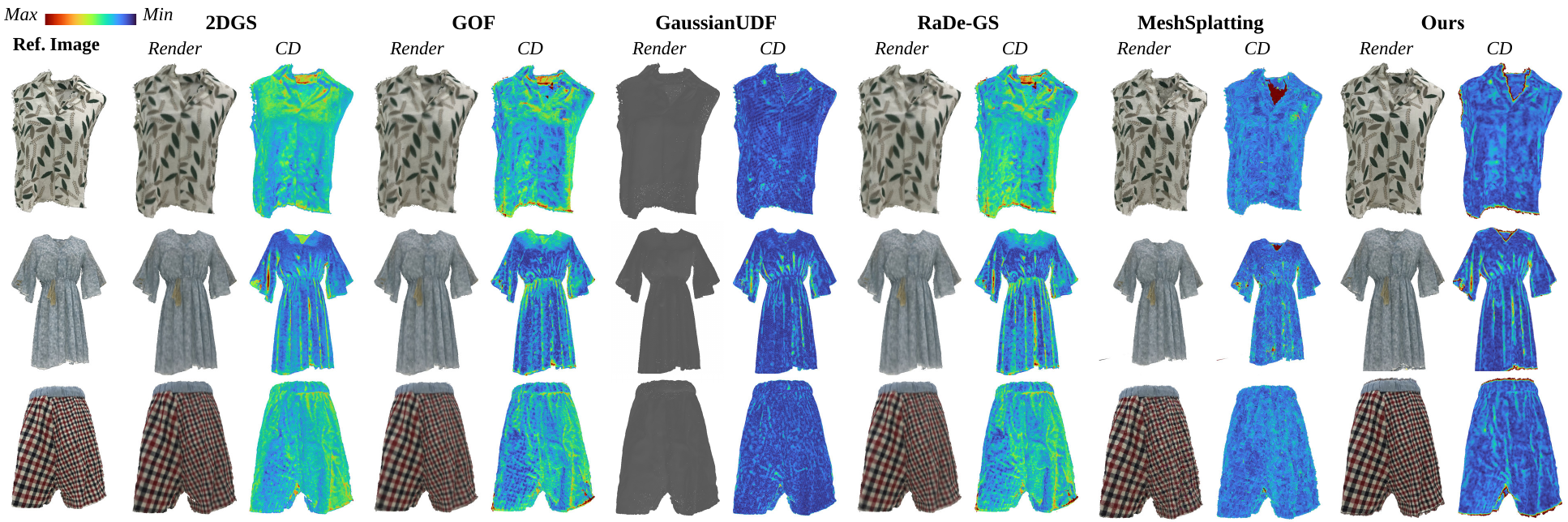}
  \caption{Qualitative comparison on representative DF3D garments. Each method is shown with an appearance rendering and a pointwise surface-distance map corresponding to the CD evaluation, where blue indicates lower error and red indicates higher error. SemChartGS preserves open garment structures and boundaries while maintaining low surface error.}
  \label{fig:df3d_qualitative}
\end{figure*}

\begin{table*}[t]
  \centering
  {\small
  \setlength{\tabcolsep}{4.5pt}
  \begin{tabular}{lcccccccc}
    \toprule
    & \multicolumn{4}{c}{DF3D} & \multicolumn{4}{c}{DTU} \\
    \cmidrule(lr){2-5}\cmidrule(lr){6-9}
    Method & CD $\downarrow$ & Vertices (k) $\downarrow$ & AR $\downarrow$ & Time (min) $\downarrow$
           & Overall $\downarrow$ & Vertices (k) $\downarrow$ & AR $\downarrow$ & Time (min) $\downarrow$ \\
    \midrule
    SuGaR~\cite{guedon2024sugar} & 3.72 & 479 & 2.11 & 108.0 & 1.701 & 86.3 & \underline{2.02} & 78.0 \\
    2DGS~\cite{huang20242d} & 2.98 & 699 & 3.17 & \textbf{6.7} & 0.934 & 143.3 & 3.72 & \textbf{8.9} \\
    GOF~\cite{yu2024gaussian} & 3.04 & 1305 & 3.11 & 66.0 & 0.829 & 549.7 & 3.28 & 72.0 \\
    GaussianUDF~\cite{li2025gaussianudf} & \textbf{1.57} & 486 & \underline{1.79} & 138.0 & \underline{0.653} & 84.6 & 2.52 & 103.2 \\
    RaDe-GS~\cite{zhang2024rade} & 3.20 & 1281 & 3.09 & 21.7 & 0.670 & 516.3 & 3.30 & \underline{16.8} \\
    MILO~\cite{guavsdon2025milo} & 2.73 & 2264 & 4.70 & 17.7 & 1.045 & 760.4 & 8.60 & 27.0 \\
    PGSR~\cite{chen2024pgsr} & 3.17 & 1127 & 3.03 & \underline{14.6} & \textbf{0.543} & 539.9 & 3.22 & 23.7 \\
    MeshSplatting~\cite{held2025meshsplatting} & 3.40 & \underline{135} & 2.88 & 27.8 & 2.050 & \underline{53.9} & 4.92 & 60.0 \\
    Ours & \underline{1.80} & \textbf{43.5} & \textbf{1.25} & 21.7 & 0.770 & \textbf{53.6} & \textbf{1.55} & 25.1 \\
    \bottomrule
  \end{tabular}}
  \caption{Surface reconstruction on DF3D and DTU. DF3D CD is reported in $10^{-3}$, while the DTU overall surface distance is reported in millimeters. Vertices are reported in thousands and runtime in minutes. AR denotes mean triangle aspect ratio.}
  \label{tab:surface_reconstruction}
\end{table*}

\begin{table}[t]
  \centering
  {\small
  \setlength{\tabcolsep}{3.5pt}
  \begin{tabular}{lcc}
    \toprule
    Stage & DF3D (min) & DTU (min) \\
    \midrule
    2DGS \& Carrier Prep. & $9.32 \pm 0.79$ & $11.61 \pm 1.17$ \\
    Semantically Guided Charts & $2.42 \pm 0.66$ & $4.08 \pm 1.39$ \\
    Chart-Cond. Mesh Refinement & $7.25 \pm 0.21$ & $6.26 \pm 1.18$ \\
    UV-Textured Asset & $2.28 \pm 0.24$ & $2.67 \pm 0.59$ \\
    \midrule
    Total (End-to-End) & $21.69 \pm 1.44$ & $25.05 \pm 3.53$ \\
    \bottomrule
  \end{tabular}}
  \caption{End-to-end per-stage runtime (mean $\pm$ std across scenes, in minutes) on a single RTX 4090 GPU.}
  \label{tab:runtime_breakdown}
\end{table}

\begin{figure*}[t]
  \centering
  \includegraphics[width=0.86\textwidth]{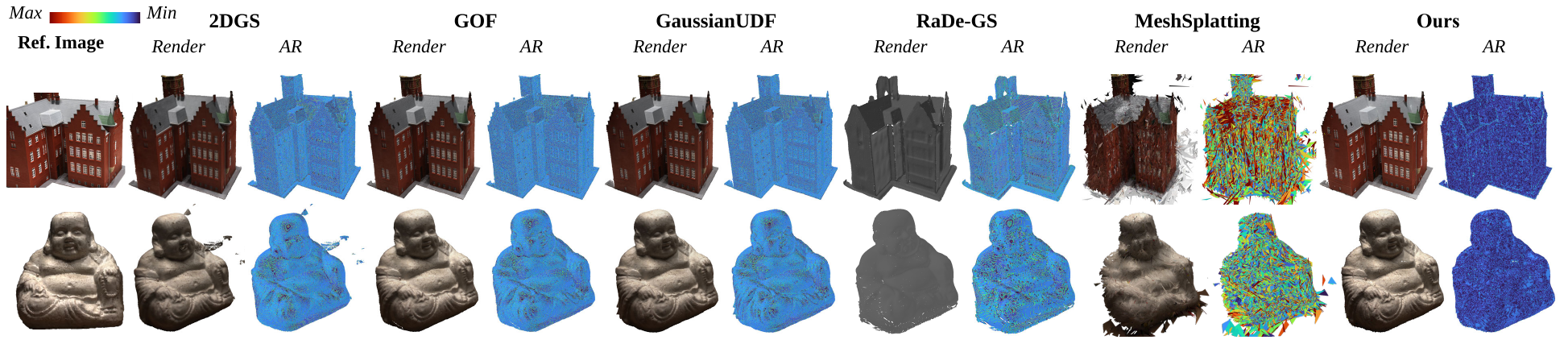}
  \caption{Qualitative comparison on representative DTU scenes. Each method is shown with an appearance rendering and a per-triangle aspect-ratio map, where blue indicates more regular triangles and red indicates poorer regularity. SemChartGS preserves surface detail while producing consistently regular tessellation.}
  \label{fig:dtu_qualitative}
\end{figure*}

\paragraph{Baselines.}
We compare the proposed method with the following state-of-the-art GS-to-mesh methods: SuGaR~\cite{guedon2024sugar}, 2DGS~\cite{huang20242d}, GOF~\cite{yu2024gaussian}, GaussianUDF~\cite{li2025gaussianudf}, RaDe-GS~\cite{zhang2024rade}, MILO~\cite{guavsdon2025milo}, PGSR~\cite{chen2024pgsr}, and MeshSplatting~\cite{held2025meshsplatting}. We evaluate all released meshes using the same coordinate normalization and evaluation protocols.

\paragraph{Implementation Details.}
We train 2DGS for 30k iterations and isotropically remesh the extracted surfaces toward 90k faces. We refine geometry and topology for 5k iterations using all training views, resized with their aspect ratios preserved to a maximum side length of 512 pixels. We then optimize a 2048-resolution texture for 5k iterations. All experiments are conducted on a single NVIDIA RTX 4090 GPU; Table~\ref{tab:runtime_breakdown} reports the end-to-end per-stage runtime breakdown.

\paragraph{Geometry and Asset Metrics.}
We report Chamfer Distance (CD) on DF3D and the official overall surface distance on DTU. Both metrics summarize surface accuracy and completeness under their respective evaluation protocols. Vertex count and runtime measure compactness and computational cost. Mesh regularity is measured by the mean aspect ratio $\mathrm{AR}=l_{\max}P/(4\sqrt{3}A)$, where $l_{\max}$, $P$, and $A$ are a triangle's longest edge, perimeter, and area. An equilateral triangle has $\mathrm{AR}=1$, with larger values indicating lower regularity. UV fragmentation counts UV-edge-connected islands per 10k faces, with connectivity requiring continuity along the shared UV edge. UV stretch P95 is the 95th percentile of per-triangle parameterization distortion, with lower values indicating less stretch.

\paragraph{Simulation Metrics.}
For simulation, relative edge strain is $|l_e^t/l_e^0-1|$, and we report the temporal maximum of its 95th percentile under wind loading. A triangle is collapsed when its area falls below 5\% of its rest area, and we report the maximum collapsed-face ratio during the drop. Success denotes completion without numerical failure. A trial is settled if, after at least 1.5 seconds of ring-down, it remains in contact with RMS velocity below $0.035$ for 120 consecutive steps. \textbf{Bold} and \underline{underlined} values denote the best and second-best results, with ties sharing the same style.

\subsection{Surface Reconstruction}

\paragraph{Open Surfaces.}
On the open-surface DF3D benchmark, Table~\ref{tab:surface_reconstruction} shows that SemChartGS achieves the second-best CD of $1.80\times10^{-3}$ with only 43.5k vertices, while producing the most compact and regular meshes. Figure~\ref{fig:df3d_qualitative} further compares garment boundaries, holes, unsupported protrusions, and local tessellation.

\paragraph{Closed Surfaces.}
On the closed-surface DTU benchmark, Table~\ref{tab:surface_reconstruction} shows that SemChartGS attains a competitive overall distance of $0.770$ while achieving the lowest vertex count of 53.6k and mean aspect ratio of 1.55. Figure~\ref{fig:dtu_qualitative} compares surface detail, mesh density, and triangle regularity.

\begin{table}[t]
  \centering
  {\small
  \setlength{\tabcolsep}{2.8pt}
  \begin{tabular}{lcccc}
    \toprule
    Method & Islands/10k $\downarrow$ & PSNR $\uparrow$ & +Tex. $\uparrow$ & SSIM $\uparrow$ \\
    \midrule
    SuGaR & 897.38 & 19.27 & 20.76 & 0.735 \\
    2DGS & 595.97 & 20.64 & \textbf{22.43} & \underline{0.802} \\
    GOF & 904.16 & 19.98 & 20.69 & 0.725 \\
    GaussianUDF & \underline{285.70} & -- & -- & -- \\
    RaDe-GS & 870.55 & 20.41 & 21.00 & 0.747 \\
    MILO & 989.32 & 18.28 & 17.86 & 0.657 \\
    PGSR & 831.72 & \underline{20.68} & 21.50 & 0.748 \\
    MeshSplatting & 8678.24 & 14.67 & 18.07 & 0.481 \\
    Ours & \textbf{4.45} & \textbf{22.21} & \underline{22.21} & \textbf{0.871} \\
    \bottomrule
  \end{tabular}}
  \caption{UV organization and rendering quality of 2048-resolution textured meshes on DTU. UV fragmentation is measured by connected UV islands per 10k faces. PSNR (dB) and SSIM evaluate each method's default output, while +Tex. reports PSNR (dB) after matched 5k-step texture optimization. A dash denotes unavailable appearance.}
  \label{tab:asset_quality_dtu}
\end{table}

\subsection{Standard Mesh Assets}

\paragraph{UV and Texture Quality.}
We parameterize all baseline meshes with the widely used xatlas library~\cite{young2018xatlas} and bake available vertex colors into 2048-resolution textures. SemChartGS instead parameterizes its \emph{semantically guided surface charts} and optimizes the resulting texture. We count UV-edge-connected components rather than exported UV indices, which depend on OBJ encoding, and report scene-averaged islands per 10k faces together with foreground PSNR and SSIM in Table~\ref{tab:asset_quality_dtu}. The released GaussianUDF meshes contain no vertex colors or other transferable appearance attributes, so we report their UV fragmentation but not rendering metrics.
SemChartGS produces $64\times$ fewer UV islands per 10k faces than the next-best method and achieves the highest default PSNR and SSIM. Even with matched 5k-step texture optimization (+Tex.), SemChartGS (22.21\,dB) still outperforms all baselines except 2DGS (22.43\,dB), which uses $134\times$ more islands.
\begin{figure*}[t]
  \centering
  \includegraphics[width=0.77\textwidth]{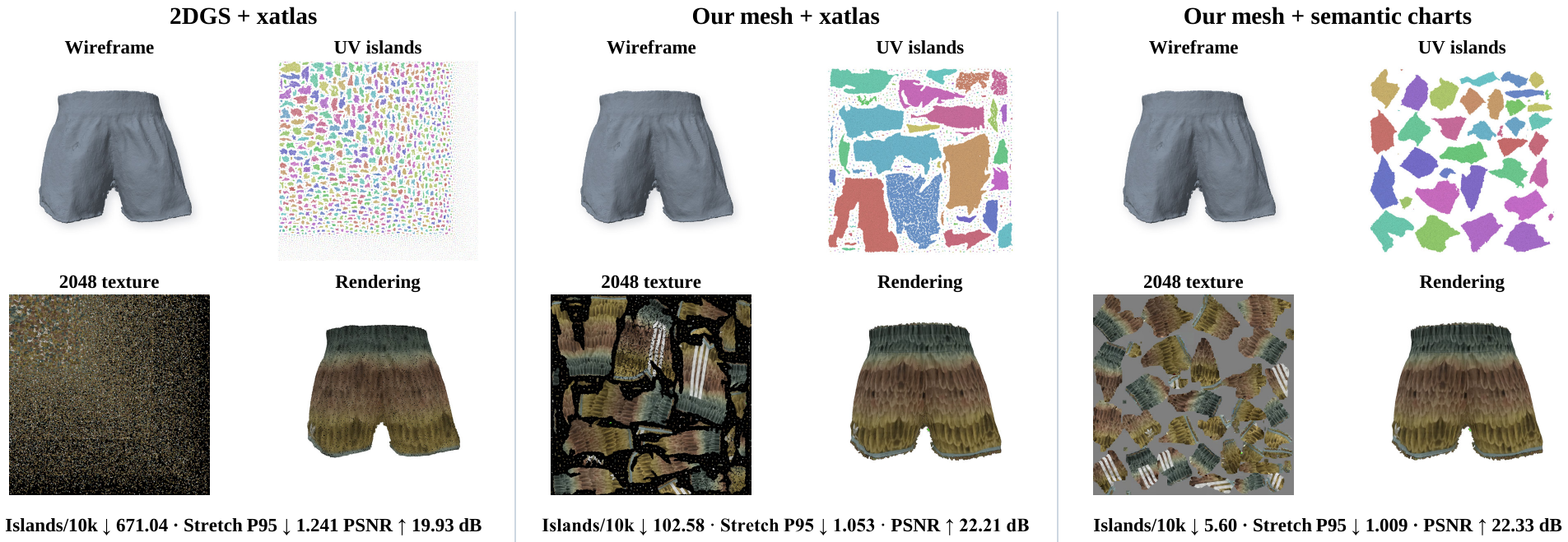}
  \caption{UV-parameterization ablation on DF3D 448. From left: the 2DGS mesh with xatlas, our refined mesh with xatlas, and our mesh with semantically guided surface charts. The fixed-mesh comparison in the last two columns shows that our charts produce larger, less distorted UV islands without degrading rendering quality.}
  \label{fig:uv_ablation}
\end{figure*}
\begin{table}[t]
  \centering
  {\small
  \setlength{\tabcolsep}{2.8pt}
  \begin{tabular}{lcccc}
    \toprule
    Method & Strain (\%) $\downarrow$ & Coll. (\%) $\downarrow$ & Success $\uparrow$ & Settled $\uparrow$ \\
    \midrule
    SuGaR & 2.94 & 0.0267 & 31/45 & 9/45 \\
    2DGS & 2.45 & 0.0156 & \textbf{45/45} & \textbf{45/45} \\
    GOF & 2.44 & 0.0156 & \textbf{45/45} & \underline{43/45} \\
    GaussianUDF & \underline{2.08} & 0.0111 & \textbf{45/45} & 32/45 \\
    RaDe-GS & 2.37 & \underline{0.0078} & \textbf{45/45} & \textbf{45/45} \\
    MILO & 2.95 & 0.0467 & 33/45 & 16/45 \\
    PGSR & 2.58 & 0.0111 & \textbf{45/45} & \textbf{45/45} \\
    MeshSplatting & 10.57 & 0.0899 & \underline{44/45} & 14/45 \\
    Ours & \textbf{1.61} & \textbf{0.0056} & \textbf{45/45} & \textbf{45/45} \\
    \bottomrule
  \end{tabular}}
  \caption{Downstream surface-shell simulation. We report the median peak edge-strain P95 on DF3D and the median peak triangle-collapse rate on DTU. Success and settled counts are measured over 45 DTU scene-seed trials.}
  \label{tab:simulation}
\end{table}

\subsection{Applications}

\begin{figure}[t]
  \centering
  \includegraphics[width=0.80\columnwidth]{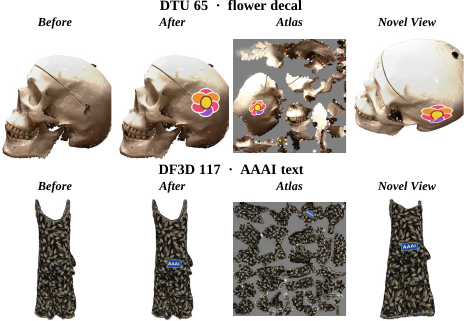}
  \caption{Texture editing on DTU and DF3D: original rendering, edited rendering, edited atlas, and novel-view result.}
  \label{fig:texture_editing}
\end{figure}

\paragraph{Texture Editing.}
The explicit atlas supports standard image-space editing without retraining the Gaussian representation, allowing decals, text, and local patterns to remain surface-aligned across novel views, as shown in Figure~\ref{fig:texture_editing}.

\paragraph{Surface Simulation.}
We evaluate the exported meshes with a shared XPBD surface-shell simulator~\cite{macklin2016xpbd}. To enforce a common computational budget and prevent raw mesh resolution from confounding the comparison, we apply identical minimal cleanup and QEM-decimate only meshes exceeding 90k faces. Meshes below this cap are not upsampled. All methods use the same synthetic material parameters and solver settings. DF3D garments undergo a crosswind loading-and-recovery cycle, while DTU objects undergo a damped drop onto a rigid plane. We use three prescribed conditions per scene, yielding 36 DF3D and 45 DTU trials for each method.

As shown in Table~\ref{tab:simulation}, SemChartGS achieves the lowest median peak edge-strain P95 of 1.61\% under wind and the lowest median triangle-collapse rate of 0.0056\% under impact, completing and settling all 45 DTU trials. Figure~\ref{fig:teaser}(b) shows a loading-and-recovery sequence. These tests assess robustness and deformation quality.

\begin{table}[tb]
  \centering
  \begingroup
  \small

  \makebox[\columnwidth][l]{\textit{(a) Surface charts}}\par\vspace{2pt}
  \begin{tabular*}{\columnwidth}{@{\extracolsep{\fill}}lcc@{}}
    \toprule
    Variant
      & \multicolumn{1}{c}{Feature disp. P95 $\downarrow$}
      & \multicolumn{1}{c}{Normal disp. $\downarrow$} \\
    \midrule
    w/o semantic guidance & \underline{0.1875} & \underline{0.3453} \\
    Ours & \textbf{0.1584} & \textbf{0.3204} \\
    \bottomrule
  \end{tabular*}

  \vspace{3pt}
  \makebox[\columnwidth][l]{\textit{(b) Chart-conditioned topology}}\par\vspace{2pt}
  \begin{tabular*}{\columnwidth}{@{\extracolsep{\fill}}lcc@{}}
    \toprule
    Variant
      & \multicolumn{1}{c}{Overall $\downarrow$}
      & \multicolumn{1}{c}{Support--gate $\uparrow$} \\
    \midrule
    w/o topology refinement & 0.7809 & -- \\
    w/o chart conditioning & \underline{0.7793} & \underline{0.031} \\
    Ours & \textbf{0.7700} & \textbf{0.909} \\
    \bottomrule
  \end{tabular*}

  \vspace{3pt}
  \makebox[\columnwidth][l]{\textit{(c) Texture construction}}\par\vspace{2pt}
  \setlength{\tabcolsep}{0pt}
  \begin{tabular*}{\columnwidth}{@{\extracolsep{\fill}}lcccccc@{}}
    \toprule
     & \multicolumn{3}{c}{DF3D} & \multicolumn{3}{c}{DTU} \\
    \cmidrule(lr){2-4}\cmidrule(lr){5-7}
    Variant & PSNR & SSIM & LPIPS & PSNR & SSIM & LPIPS \\
    \midrule
    w/o tex. ref. & 20.39 & 0.778 & 0.142 & 19.09 & 0.701 & 0.302 \\
    w/o DSSIM & \underline{21.83} & \underline{0.850} & \underline{0.076}
              & \underline{22.16} & \underline{0.857} & \underline{0.139} \\
    Ours & \textbf{21.85} & \textbf{0.852} & \textbf{0.075}
         & \textbf{22.21} & \textbf{0.871} & \textbf{0.133} \\
    \bottomrule
  \end{tabular*}
  \endgroup
  \caption{Core ablations. (a) Within-chart feature and normal dispersion on DTU. (b) DTU overall distance and support--gate correlation. (c) Texture construction on DF3D and DTU (PSNR$\uparrow$, SSIM$\uparrow$, LPIPS$\downarrow$) with fixed mesh and UVs.}
  \label{tab:module_ablation}
\end{table}

\subsection{Ablation Studies}

\paragraph{Surface Charts.}
We report P95 chart dispersion as the mean cosine distance of face features to their chart centroid, with normal dispersion defined analogously. Support--gate correlation is Pearson's correlation between chart-local face support $s_f$ and probability $q_f$.

Using frozen PartField features, Panel (a) of Table~\ref{tab:module_ablation} shows that semantic guidance lowers feature and normal dispersion, yielding more coherent charts and reducing DTU fragmentation from 0.73 to 0.61 extra fragments per initial chart (islands/10k: 4.62 to 4.45). Gaussian VSA (4.46) also outperforms graph clustering (4.76) and carrier-mesh VSA (5.82), while Figure~\ref{fig:uv_ablation} confirms more coherent UV islands than xatlas with lower stretch on the same mesh.

\paragraph{Chart-Conditioned Topology.}
Panel (b) shows that removing topology refinement or chart conditioning degrades accuracy. The near-zero support--gate correlation of the global gate confirms that chart conditioning aligns face decisions with local Gaussian support. On DF3D, topology refinement recovers garment openings, cutting hole overfill from 39.22\% to 11.19\% while boosting 2D boundary F-score (0.6286 to 0.8277) and foreground IoU (93.04\% to 96.43\%).

\paragraph{Texture Construction.}
With geometry, topology, and UV coordinates fixed, Panel (c) shows that multi-view $\ell_1$ refinement substantially improves Gaussian-to-UV initialization, while DSSIM further improves all appearance metrics.

\section{Conclusion}
\label{sec:conclusions}

We presented SemChartGS for reconstructing compact, regular, UV-textured mesh assets from calibrated multi-view images using semantically guided surface charts shared by mesh refinement and UV construction.
Experiments demonstrate competitive surface accuracy, coherent UV domains, effective texture editing, and robust surface simulation.

\paragraph{Limitation.} Our method recovers only color textures; future work can also estimate roughness, metallicity, and normal maps for physically based rendering.

\section*{Acknowledgments}
This work was supported by the National Major Science and Technology Projects (grant number 2022ZD0117000), the National Natural Science Foundation of China (grant number 62202426), and the Shanghai Institute for Mathematics and Interdisciplinary Sciences (SIMIS) Fund (grant number SIMIS-ID-2025-AD).

\bibliography{aaai2027}

\end{document}